\documentclass[letterpaper]{article}
\usepackage[preprint]{aaai2027}
\usepackage[hyphens]{url}
\usepackage{graphicx}
\usepackage{amsmath}
\usepackage{amssymb}
\usepackage{booktabs}
\usepackage{natbib}
\usepackage{caption}
\usepackage{xspace}

\newcommand{\datasetname}{ContAff\xspace}
\newcommand{\methodname}{ContAff-Bind\xspace}
\usepackage{pifont}
\usepackage{array}
\usepackage{multirow}
\newcommand{\cmark}{\ding{51}}
\newcommand{\xmark}{\ding{55}}
\title{ContAff: Measuring Interaction Responsiveness in\\
Contact-Aligned 3D Affordance Grounding}
\author{
    Tianming Xu\textsuperscript{\rm 1},
    Ziyi Wang\textsuperscript{\rm 1},
    Xinshun Wang\textsuperscript{\rm 1},
    Jianian Gong\textsuperscript{\rm 1},\\
    Yuqi Su\textsuperscript{\rm 2},
    Yiwei Wang\textsuperscript{\rm 3},
    Yujun Cai\textsuperscript{\rm 3},
    Mengyuan Liu\textsuperscript{\rm 1}\corresponding
}
\affiliations{
    \textsuperscript{\rm 1}State Key Laboratory of General Artificial Intelligence, Peking University Shenzhen Graduate School, China\\
    \textsuperscript{\rm 2}Peking University Shenzhen Graduate School, China\\
    \textsuperscript{\rm 3}Southeast University, China\\
    liumengyuan@pku.edu.cn
}

\begin{document}

\maketitle

\begin{abstract}
An interaction image reveals not only what an object affords, but where that affordance is realized through contact. Yet current benchmarks score interactions independently, so a model can perform well while producing nearly the same plausible heatmap for different contacts on the same object. Such a model follows an object prior, not the depicted interaction. We call this missing ability \emph{interaction responsiveness}. To measure it, we formulate \emph{contact-aligned 3D affordance grounding} and introduce \datasetname{}, a benchmark with frame-specific 3D targets and $3.31$M unique unordered same-object pairs. We introduce two evaluation settings: Setting~1 measures single-interaction localization; Setting~2 evaluates interaction responsiveness through a controlled response-recovery protocol. Each Setting~1 predictor is frozen, and the same capacity-controlled pair adapter measures whether its representation supports recovering contact change while preserving stable regions. Our reference model, \methodname{}, preserves the spatial support of local contact evidence by binding dense image patches to multi-scale 3D surface anchors. Experiments on seen and unseen objects show that localization scores can mask response failures. On both splits, \methodname{} ranks first in Setting~1 aIoU and in all four response metrics under the controlled Setting~2 protocol. \datasetname{} makes image conditioning a testable behavior rather than a property assumed from the input.
\end{abstract}

\begin{links}
    \link{Project}{https://forroxy.github.io/ContAff/}
\end{links}

\section{Introduction}

Consider two demonstrations of the same mug. In one image, a person grasps the handle. In the other, the person supports the body. A model that predicts a handle-centered 3D heatmap for both images produces a plausible affordance on the mug, but it misses the contact shown in the second image. The repeated heatmap gives no evidence that the model used the interaction to decide where the affordance was realized. This distinction matters for learning from demonstration. The contacted surface constrains how an object is held or manipulated and links the observed action to the part of the object that realizes it \cite{brahmbhatt2020contactposedatasetgraspsobject,grady2021contactopt}.

\begin{figure}[!t]
\centering
\includegraphics[width=\columnwidth]{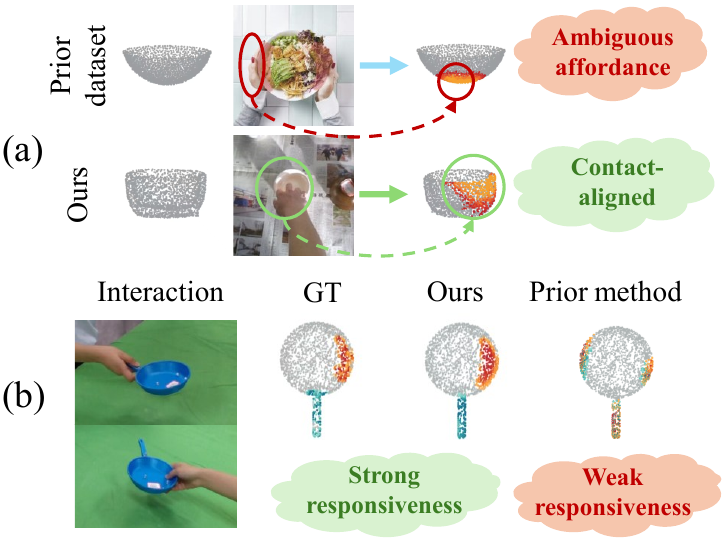}
\caption{Contact alignment and response. (a) \datasetname{} assigns each interaction a frame-specific contact target on a canonical point cloud. (b) Red and blue denote the two interaction-specific heatmaps. A responsive model follows the observed contact, whereas a weakly responsive one produces similar heatmaps despite distinct contacts.}
\label{fig:teaser}
\end{figure}

The gap we address lies in the datasets and evaluation protocols used for image-conditioned 3D affordance grounding \cite{yang2023grounding3dobjectaffordance,shao2025greatgeometryintentioncollaborativeinference}. Under existing standard protocols, the ground-truth heatmap does not necessarily mark where the person contacts the object in the input image. Each image is evaluated on its own by comparing the prediction with that heatmap. The protocol does not compare predictions from different interactions with the same object. A model can therefore achieve strong average localization by relying on object or category regularities, even if its heatmap changes little when the depicted contact changes. Existing scores can show that a heatmap is plausible for the object, but not whether it follows the interaction in the image (Fig.~\ref{fig:teaser}).

We call the behavior missing from this evaluation \emph{interaction responsiveness}. When the observed contact moves, a responsive heatmap should move to the corresponding surface region. Regions unaffected by the interaction should remain stable. We use \emph{static localization} to refer to the standard single-interaction protocol, which scores one predicted heatmap against one target. Static localization measures individual predictions, but it does not directly measure their response to a change in interaction.

To measure this behavior, we formulate \emph{contact-aligned 3D affordance grounding} and introduce \datasetname{}, a dataset and benchmark for this task. Every interaction frame has its own 3D contact target. Frames of the same object share a canonical point cloud and point order, allowing predictions to be compared point by point as the interaction changes. Setting~1 evaluates contact-aligned localization for individual interactions. Setting~2 evaluates interaction responsiveness on paired interactions of the same object. To separate responsiveness retained in the representation from pair-specific model capacity, we freeze each Setting~1 model and fit an independent copy of the same lightweight response adapter. The resulting scores measure how readily interaction-change information can be recovered from each frozen representation under identical pair capacity.

Beyond the dataset and benchmark, we introduce \methodname{} as our reference method for contact-aligned grounding. Contact cues are often small or occluded, and a global interaction token can discard the spatial support needed to identify a 3D surface region. \methodname{} refines localized cues and preserves their support in a dense patch field. It then binds this field to multi-scale 3D surface anchors before point-level decoding. Experiments on seen and unseen objects reveal response failures hidden by conventional localization metrics. Across both splits, \methodname{} leads Setting~1 aIoU and all four response metrics under the controlled Setting~2 protocol. On unseen objects, it also leads native Change IoU, Direction, and Magnitude without the adapter. A grounded prediction should therefore not only be plausible for the object, but also faithful to the depicted interaction. \datasetname{} makes this distinction measurable.

\section{Related Work}

\paragraph{3D affordance grounding.} Geometry-centric methods infer usable regions, actions, or parts without an observed interaction \cite{mo2021where2act,deng20213daffordancenetbenchmarkvisual,wu2022vatmart,geng2023gapartnet}. ComA and IAAO model broader interaction patterns or articulated affordances, while recent work transfers 2D semantics to 3D affordance masks \cite{kim2024coma,zhang2025iaao,huang2026unlocking}. IAGNet introduced PIAD for single-image grounding and GREAT introduced PIADv2; LMAffordance3D and HAMMER add language or multimodal cues \cite{yang2023grounding3dobjectaffordance,shao2025greatgeometryintentioncollaborativeinference,zhu2025grounding3dobjectaffordance,yao2026hammerharnessingmllmcrossmodal}. MIFAG, VAGNet, and EgoChoir draw on multiple images, videos, or egocentric views \cite{gao2025learning2dinvariantaffordance,vagnet2026,yang2024egochoir}. Most lack frame-aligned contact, and none tests response across controlled same-object pairs, as Winoground and contrast sets do with minimally different inputs \cite{thrush2022winoground,gardner2020contrast}.

\begin{table}[!t]
\centering
\small
\setlength{\tabcolsep}{1.5pt}
\begin{tabular*}{\columnwidth}{@{\extracolsep{\fill}} lccccc}
\toprule
\multirow{2}{*}{Dataset} & \multicolumn{3}{c}{Supervision unit} & \multicolumn{2}{c}{Evaluation unit} \\
\cmidrule(lr){2-4}\cmidrule(lr){5-6}
 & Surface & Image & Frame GT & Pair ctrl. & Response \\
\midrule
3D AffordanceNet & \cmark & \xmark & \xmark & \xmark & \xmark \\
MIPA             & \cmark & \cmark & \xmark & \xmark & \xmark \\
PIAD             & \cmark & \cmark & \xmark & \xmark & \xmark \\
PIADv2           & \cmark & \cmark & \xmark & \xmark & \xmark \\
AGPIL            & \cmark & \cmark & \xmark & \xmark & \xmark \\
ContactPose      & \cmark & \cmark & \cmark & \xmark & \xmark \\
\midrule
\datasetname{} (ours) & \cmark & \cmark & \cmark & \cmark & \cmark \\
\bottomrule
\end{tabular*}
\caption{Supervision and evaluation under standard released settings. \emph{Frame GT} is image-aligned 3D contact; \emph{Pair ctrl.} is a same-object pair on a shared canonical point cloud. Only \datasetname{} supports both for response evaluation.}
\label{tab:datasetcompare}
\end{table}

\paragraph{Affordance learning from human interactions.} Human-object interactions reveal where objects are touched and used, providing valuable evidence for affordance learning. Image-space methods exploit this evidence through supervised masks or interaction-derived weak supervision \cite{do2018affordancenet,luo2022exocentric,li2023locate}. Hands and egocentric video further reveal contact and spatial affordances, with recent work improving few-shot or interaction-aware learning \cite{goyal2022handsprobes,murlabadia2023multilabel,li2024ooal,jang2024intra,wang2025reasoningmamba}. VRB extracts contacts and post-contact motion, Robo-ABC transfers contacts across categories, and a Geometry-guided Affordance Transformer predicts functional masks \cite{bahl2023vrb,ju2024roboabc,li2025preciseaffordances}. Their outputs remain 2D contacts, motions, or masks rather than frame-specific 3D targets that localize each interaction on the object surface.

\paragraph{Contact and 3D interaction resources.} ContactDB, ContactPose, HOT, and large-scale hand-contact detection annotate contact \cite{brahmbhatt2019contactdb,brahmbhatt2020contactposedatasetgraspsobject,chen2023detectinghumanobjectcontactimages,shan2020handscontact}, and DECO and CONTHO infer 3D contact from single images \cite{tripathi2023deco,nam2024contho}. ObMan, HO-3D, DexYCB, H2O, OakInk, AssemblyHands, OakInk2, AffordPose, and HOT3D cover hand-object pose, intent, bimanual motion, and egocentric views \cite{hasson2019obman,hampali2020honnotate,chao2021dexycb,kwon2021h2o,yang2022oakink,ohkawa2023assemblyhands,zhan2024oakink2,jian2023affordpose,banerjee2024hot3d}. Whole-body and long-form resources include GRAB, BEHAVE, ARCTIC, HOI4D, EPIC-KITCHENS, Ego4D, and Ego-Exo4D \cite{taheri2020grab,bhatnagar2022behave,fan2023arctic,liu2022hoi4d,damen2022epic100,grauman2022ego4d,grauman2024egoexo4d}. These resources support contact and interaction analysis, but were not designed to test whether same-object predictions follow contact changes. We construct \datasetname{} from DexYCB, OakInk, HOI4D, and HOT3D for response evaluation across interactions with the same object.

\section{Dataset and Benchmark}

\begin{figure*}[!t]
\centering
\includegraphics[width=\textwidth]{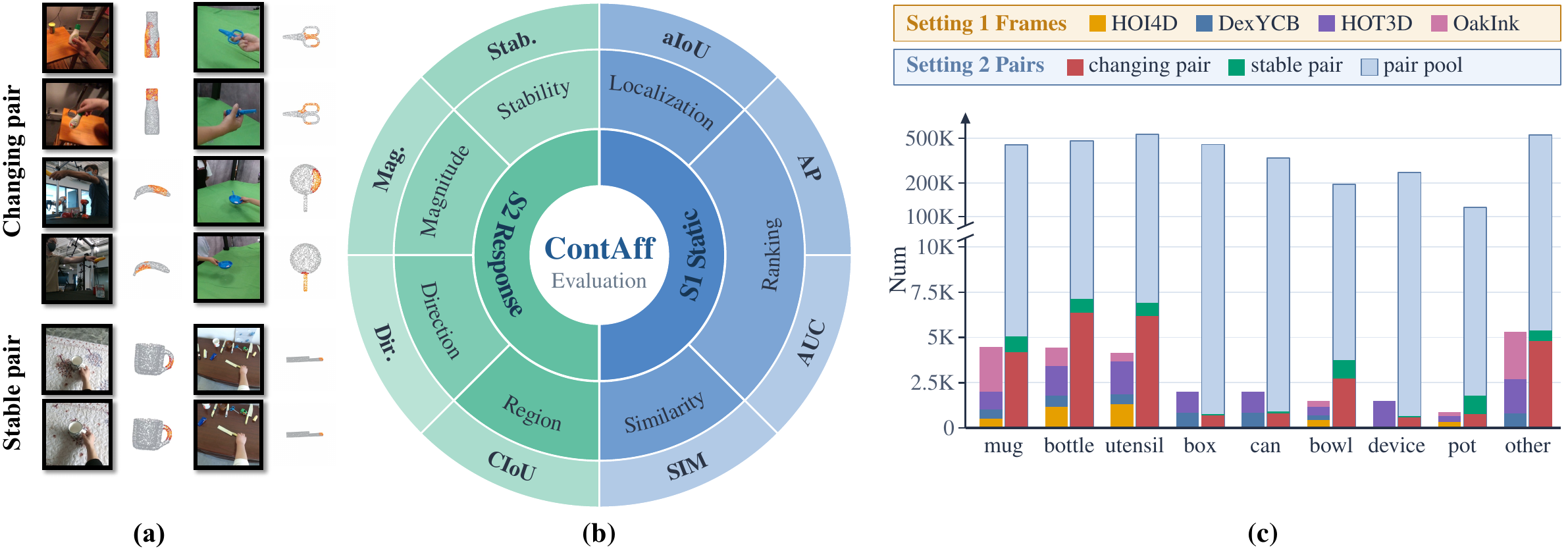}
\caption{\datasetname{} overview and statistics. (a) Contact-changing and contact-stable pairs sharing a canonical point cloud. (b) Setting~1 localization and Setting~2 responsiveness; rings denote setting, property, and metric, abbreviated as in Table~\ref{tab:main-results}. (c) Unseen-regime Setting~1 frames, the $3.31$M-pair candidate pool, and sampled changing/stable pairs used for Setting~2 evaluation.}
\label{fig:stats}
\end{figure*}

\subsection{Task Definition}

We formalize \emph{contact-aligned 3D affordance grounding} as follows. The input is a real interaction image $I$, the canonical point cloud $P=\{p_i\}_{i=1}^{N}$ ($N{=}2048$) of the depicted target object, and a prompt $T$ naming the target object and active hand. A model predicts a continuous point-level heatmap $\hat{\phi}\in[0,1]^N$, where $\hat{\phi}_i$ scores contact at canonical point $p_i$. Higher scores indicate stronger evidence that the active hand contacts the corresponding surface point. The ground-truth heatmap $\phi$ is defined on the same canonical points and derived from frame-level hand--object geometry.

Rather than choosing an affordance category or predicting generally usable regions, the task localizes the surface contact realized in the given interaction. The target changes with contact but remains as consistent as possible under contact-irrelevant visual variations. Frame-level contact labels supervise contact localization per interaction. Pairing different interactions of the same object allows us to evaluate whether predictions change correctly with contact (Table~\ref{tab:datasetcompare}).

\subsection{Dataset Construction}

\paragraph{Sources and canonical geometry.} \datasetname{} integrates real interaction frames and hand--object geometry from DexYCB \cite{chao2021dexycb}, OakInk \cite{yang2022oakink}, HOI4D \cite{liu2022hoi4d}, and HOT3D \cite{banerjee2024hot3d}. Released object models and per-frame poses place the active hand in object coordinates. Each object group shares a canonical point cloud of $2048$ points on which all frame heatmaps are defined, enabling pointwise comparison across interactions.

\paragraph{Frame selection and targets.} We retain frames with identifiable target objects and active hands, complete and visually verifiable contact regions, and valid poses and geometry. For each canonical point, we compute the unsigned Euclidean distance to the nearest active-hand vertex. Points within $8$\,mm receive Gaussian contact weights with $\sigma{=}3.5$\,mm; graph-based surface consolidation produces the continuous heatmap. No category-level or temporally aggregated label is used. This keeps every target tied to the contact shown in its corresponding frame rather than a generic affordance prior.

\paragraph{Quality control.} After restricting candidates to benchmark objects, automated checks reject 10.76\% for insufficient contact evidence, invalid masks or geometry, or degenerate heatmaps. During subsequent independent visual review, annotators remove 9.78\% of the reviewed candidates by consensus.

\paragraph{Object groups and pair construction.} We group frames by object instance, with one canonical point cloud and point order shared across the group. Within each group, we form each unordered pair once and label it \emph{contact-stable} if its ground-truth heatmaps differ by at least $0.08$ on fewer than $5\%$ of points, and \emph{contact-changing} otherwise. Pair sampling is uniform, and neither it nor the response metrics use this label, so the cutoff affects no reported score.

\begin{table}[!t]
\centering
\small
\setlength{\tabcolsep}{2.5pt}
\begin{tabular*}{\columnwidth}{@{\extracolsep{\fill}} lcccccc}
\toprule
\multirow{2}{*}[-0.4ex]{Split} & \multicolumn{3}{c}{Seen} & \multicolumn{3}{c}{Unseen} \\
\cmidrule(lr){2-4}\cmidrule(lr){5-7}
 & Groups & Frames & Pairs & Groups & Frames & Pairs \\
\midrule
train & 296 & 20{,}230 & 2{,}063{,}068 & 246 & 21{,}650 & 2{,}882{,}265 \\
val   & 233 & 2{,}919  & 38{,}573    & 27  & 2{,}308  & 208{,}886 \\
test  & 233 & 2{,}950  & 39{,}078    & 27  & 2{,}274  & 223{,}571 \\
total & 297 & 26{,}099 & 2{,}140{,}719 & 300 & 26{,}232 & 3{,}314{,}722 \\
\bottomrule
\end{tabular*}
\caption{Split statistics and unique unordered same-object candidate pools. Frames are disjoint across splits. Unseen also keeps object groups disjoint, whereas a seen group may be counted in more than one split.}
\label{tab:splits}
\end{table}

\begin{figure*}[!t]
\centering
\includegraphics[width=0.9914827\textwidth]{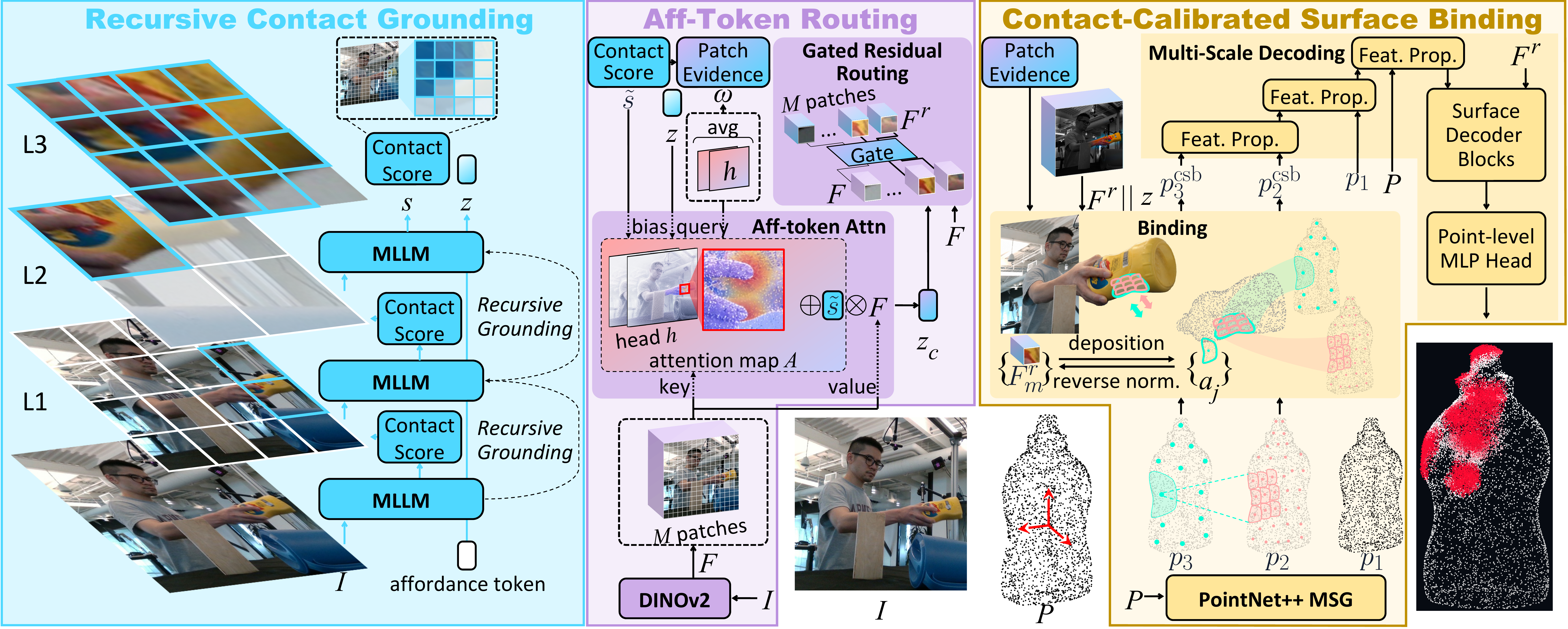}
\caption{\methodname{} architecture. Recursive Contact Grounding produces the Aff token $z$ and dense contact scores $s$. The Router combines them with DINOv2 patches to produce routed tokens $F^{\mathrm r}$. CSB concatenates $F^{\mathrm r}$ with $z$, binds the complete condition field to multi-scale 3D anchors, and decodes point-level contact.}
\label{fig:pipeline}
\end{figure*}

\subsection{Dataset Statistics}

\datasetname{} contains $300$ object groups in unseen and $297$ in seen, covering $26{,}232$ and $26{,}099$ curated interaction frames, respectively. These groups yield $3.31$M and $2.14$M unique unordered same-object pairs. Setting~2 tests $11{,}194$ seen and $2{,}819$ unseen pairs; $89.2\%$ of the unseen pairs are contact-changing. The benchmark covers $35$ object categories (Table~\ref{tab:splits}, Fig.~\ref{fig:stats}).

\subsection{Evaluation Protocols}

\paragraph{Seen and unseen regimes.} Frames are disjoint across splits. \emph{Unseen} also holds out object groups to test generalization to new object instances. \emph{Seen} may place different frames from one group in multiple splits, testing new interactions with previously observed instances; its splits are segment-disjoint (mean segment $1.69$\,s), so no test frame has a training frame within $1$\,s.

\paragraph{Setting 1: single-interaction localization} compares predicted and ground-truth 3D heatmaps per interaction. After binarizing the ground truth, we report aIoU averaged over 11 fixed prediction thresholds, average precision (AP), ROC-AUC, and distributional similarity (SIM).

\paragraph{Setting 2: interaction responsiveness} evaluates each unordered same-object pair once. Let $t_A,t_B$ be the ground-truth heatmaps and $s_A,s_B$ the predictions for endpoints A and B, with $\Delta t=t_A-t_B$ and $\Delta s=s_A-s_B$. \emph{Change IoU} overlaps thresholded change supports ($|\Delta t|\ge0.08$), \emph{Direction Accuracy} tests sign agreement on changed points, \emph{Magnitude Score} symmetrically compares $\sum|\Delta s|$ and $\sum|\Delta t|$ on those points, and \emph{Stable Rate} measures near-zero $|\Delta s|$ on stable points ($|\Delta t|\le0.03$). Identical endpoint heatmaps maximize Stable Rate but score zero on the other three metrics; high Stable Rate with low Change IoU can thus indicate under-response, so they must be read jointly. All scores are endpoint-swap-invariant and macro-averaged over object groups.

\section{Method}

\subsection{Overview}

\methodname{} is organized around one requirement: the small contact cue in an interaction image must remain spatially identifiable when it reaches the 3D object surface. A global interaction token can preserve contact semantics while compressing the image locations that support them, and no calibrated correspondence is given between image patches and the canonical point cloud. Given $(I,P,T)$, Recursive Contact Grounding therefore produces a contact-conditioned Aff token and patch-level evidence. The Aff-token Router injects both into a complete dense visual field, and Contact-Calibrated Surface Binding (CSB) establishes soft associations between that field and multi-scale 3D anchors. Feature propagation and point decoding then produce $\hat{\phi}\in[0,1]^N$ over the $N$ object points. Figure~\ref{fig:pipeline} shows the single-image model trained in Setting~1. It contains no pair-specific operation; for Setting~2, the model is frozen and only the shared response adapter added on top is trained.

\subsection{Recursive Contact Grounding}

Recursive Contact Grounding identifies the image patches that support the depicted hand--object contact. Contact occupies a small image region, yet locating it requires full interaction context. The grounder $\mathcal{G}$ therefore first searches a coarse full-image grid and recursively refines supported cells. A fixed instruction template $T$ names the target object and active hand but provides neither a contact-role tag nor an affordance label. The module outputs
\begin{equation}
(z,\,s)=\mathcal{G}(I,T).
\label{eq:ground}
\end{equation}
The coarse-to-fine branch produces patch support scores $s\in[0,1]^M$, while a full-image readout produces the contact-conditioned Aff token $z$. We resize the score map to the dense encoder lattice, whose normalized patch coordinates are $X\in[-1,1]^{M\times2}$. Together, $(z,s,X)$ provide contact semantics, localized evidence, and patch positions.

\subsection{Aff-Token Routing}

The Aff token supplies semantics, while frozen DINOv2 descriptors $D\in\mathbb{R}^{M\times d_D}$ \cite{oquab2024dinov2} retain dense image structure. We project $D$ and add a positional encoding of $X$ to obtain $F\in\mathbb{R}^{M\times d}$. Let $v_m$ mark valid patches and $\widetilde{s}_m=f+(1-f)s_m$, with invalid entries masked. Score-biased attention retrieves contact-supported context:
\begin{equation}
A=\operatorname{softmax}\!\left(\frac{Q(z)K(F)^\top}{\sqrt d}+\beta\widetilde{s}\right).
\label{eq:routing-attn}
\end{equation}
Each head averages $F$ with $A$; concatenation gives $c$ and $z_c=z+\alpha W_oc$, where $\alpha=\sigma(\theta_\alpha)$. Let $\rho_m$ be head-mean attention. For $x\in\{s,\rho\}$, define $\bar{x}_m=x_m/(\max_{n:v_n=1}x_n+\epsilon)$ and $q_m(x)=f+(1-f)\bar{x}_m$. The exact patch evidence is
\begin{equation}
\omega_m=v_m\mathrm{clip}_{[f,1]}\!\left(
q_m(s)\frac{1+q_m(\rho)}{2}\right).
\label{eq:routing-prior}
\end{equation}
For $\bar g_m=\sigma(G([F_m;z_c;F_m\odot z_c]))$, the gate is $g_m=\max(\bar g_m,\kappa\omega_m)\in[0,1]$. A second MLP predicts $\Delta_m$ from $[F_m;z_c;F_m\odot z_c;F_m-z_c]$, giving
\begin{equation}
F_m^{\mathrm r}=F_m+\alpha g_m\Delta_m.
\label{eq:routing-feature}
\end{equation}
All $M$ patches remain, with no crop or top-$k$ selection. The base Aff token is appended as a global anchor, so CSB receives the routed field, evidence weights, and global semantics. Contact support remains primary, attention supplies a bounded boost, and the lower-bounded residual strengthens compatible patches without erasing context.

\subsection{Contact-Calibrated Surface Binding}

Given $F^{\mathrm r}$ and $\omega$, CSB transfers routed evidence without camera calibration or pixel-to-point correspondence. A PointNet++ MSG backbone \cite{qi2017pointnetplusplus} encodes $P$ into fine features $p_1$, middle anchors $p_2$, and coarse anchors $p_3$. At $p_2$ or $p_3$, let $b_j$ denote the $j$-th anchor feature. CSB evaluates their affinity by comparing $b_j$ with routed token $F_m^{\mathrm r}$:
\begin{equation}
E_{mj}=
\frac{\left\langle
\operatorname{norm}_2(W_fF_m^{\mathrm r}),\,
\operatorname{norm}_2(W_b b_j)\right\rangle}{\tau}.
\label{eq:csb-affinity}
\end{equation}
Let $w_m\in[0,1]$ be the calibrated token weight derived from $\omega_m$. The deposition map is $D_{mj}=\operatorname{softmax}_j(E_{mj})$ and
\begin{equation}
r_j=\left[\frac{\max_m w_mD_{mj}}
{\max_\ell\max_m w_mD_{m\ell}+\epsilon}\right]^\gamma\in[0,1].
\label{eq:csb-score}
\end{equation}
The reverse normalization $R_{jm}=\operatorname{softmax}_m(E_{mj}+\log(w_m+\epsilon))$ retrieves $c_j=\sum_mR_{jm}V(F_m^{\mathrm r})$. The resulting bound feature updates anchor $b_j$ as
\begin{equation}
b'_j=b_j+(1+r_j)\mathcal{R}([b_j;c_j;r_j]).
\label{eq:csb}
\end{equation}
The residual path preserves the point-backbone feature, while $r_j$ calibrates update magnitude. The complementary normalizations separate where evidence is deposited from which visual content each anchor retrieves. Weak or diffuse evidence therefore produces a small residual instead of overwriting geometry. Independent CSB instances produce $p_3^{\mathrm{csb}}$ and $p_2^{\mathrm{csb}}$, allowing coarse anchors to establish object-level support before middle anchors refine its location.

\paragraph{Multi-scale decoding.} Three-neighbor interpolation and skip fusion propagate $p_3^{\mathrm{csb}}$ through $p_2^{\mathrm{csb}}$ and the finer point hierarchy to the original points. The surface decoder attends to both the propagated 3D anchors and the complete condition field, consisting of all routed patches and the appended Aff token, so image evidence remains accessible after geometric downsampling. A point head maps the decoded feature to $\hat{\phi}_i$.

\subsection{Setting 2 Response Adapter}

Setting~2 equalizes pair-specific capacity, not the native Setting~1 architecture. Each frozen method retains its input and preprocessing. We cache endpoint heatmaps and project its complete scalar-head input $h$ to a shared 512-dimensional interface with a fixed semi-orthogonal map. For $d_0=\hat{\phi}_A-\hat{\phi}_B$, the adapter changes only this signed difference:
\begin{equation}
d'=\gamma_\theta(x_{\rm e})d_0+\rho_\theta(x_{\rm e},x_{\rm o}).
\label{eq:setting2-adapter}
\end{equation}
Here $\gamma_\theta$ is positive and swap-even, $\rho_\theta$ is bounded and swap-odd, and outputs remain centered on the frozen pair mean. Zero initialization gives the identity; endpoint exchange swaps the outputs. Every copy has 1,016,450 trainable parameters and shares the topology, mapping, candidate grid, pair protocol, and budget across seen and unseen. Scores therefore measure frozen-representation recoverability under equal pair capacity. Fixed metric thresholds make raw-output scores depend on each head's output scale; the shared adapter removes this factor and tests whether the frozen representation encodes the change, which any response requires. The projection is isometric for 256-D and 512-D features and compresses 1536-D ones, including ours.

\subsection{Training Objective}

The grounder is trained with 2D contact-patch supervision from SAM~3 pseudo-labels \cite{carion2026sam3}, which train only this core component of \methodname{}, and then frozen; DINOv2 is always frozen. Setting~1 optimizes the remaining model with
\begin{equation}
\mathcal{L}_1=\mathcal{L}_{\rm heat}+\lambda_r\mathcal{L}_{\rm route}
+\lambda_a\mathcal{L}_{\rm anchor}+\lambda_b\mathcal{L}_{\rm CSB}.
\label{eq:setting1-objective}
\end{equation}
The four terms supervise the final heatmap, routing, intermediate anchors, and surface binding, respectively; no direct regression target is applied to $r_j$.
Setting~2 freezes every Setting~1 parameter and optimizes only $\theta$:
\begin{equation}
\mathcal{L}_2=\mathcal{L}_{\rm end}
+\lambda_{\Delta}\mathcal{L}_{\Delta}
+\lambda_{\rm id}\mathcal{L}_{\rm id}
+\lambda_{\gamma}\mathcal{L}_{\gamma}
+\lambda_{\rho}\mathcal{L}_{\rho}.
\label{eq:setting2-objective}
\end{equation}
$\mathcal{L}_{\rm end}$ combines endpoint MSE and BCE; $\mathcal{L}_{\Delta}$ is target-energy-weighted continuous-difference Smooth-L1. The other terms regularize endpoint deviation, log gain, and signed residual. No evaluation metric, threshold, or discrete mask enters training.

\section{Experiments}

\subsection{Experimental Setup}

\begin{table*}[!t]
\centering
\small
\setlength{\tabcolsep}{0.65pt}
\begin{tabular*}{\textwidth}{@{\extracolsep{\fill}} ll cccc cccc cccc cccc}
\toprule
\multirow{3}{*}[-1.5ex]{Method} & \multirow{3}{*}[-1.5ex]{Venue}
& \multicolumn{8}{c}{Setting~1: localization}
& \multicolumn{8}{c}{Setting~2: responsiveness} \\
\cmidrule(lr){3-10} \cmidrule(lr){11-18}
& & \multicolumn{4}{c}{Seen} & \multicolumn{4}{c}{Unseen}
& \multicolumn{4}{c}{Seen} & \multicolumn{4}{c}{Unseen} \\
\cmidrule(lr){3-6} \cmidrule(lr){7-10} \cmidrule(lr){11-14} \cmidrule(lr){15-18}
& & aIoU & AP & AUC & SIM & aIoU & AP & AUC & SIM
& CIoU & Dir. & Mag. & Stab. & CIoU & Dir. & Mag. & Stab. \\
\midrule
PMF$^{\dagger}$      & ICCV'21    & 0.257 & 0.462 & 0.823 & 0.407 & 0.135 & 0.257 & 0.682 & 0.272 & 0.380 & \underline{0.706} & 0.672 & 0.660 & 0.267 & 0.557 & 0.471 & 0.555 \\
PFusion$^{\dagger}$  & CVPR'18    & 0.255 & 0.460 & 0.824 & 0.407 & 0.119 & 0.268 & 0.692 & 0.272 & 0.398 & 0.706 & 0.604 & 0.709 & 0.278 & 0.569 & 0.403 & 0.633 \\
XMFNet$^{\dagger}$   & NeurIPS'22 & 0.219 & 0.405 & 0.783 & 0.355 & 0.143 & 0.270 & 0.695 & 0.299 & \underline{0.408} & 0.696 & 0.677 & \underline{0.718} & 0.310 & 0.583 & 0.530 & 0.549 \\
LEMON-3D             & CVPR'24    & 0.254 & 0.456 & 0.821 & 0.394 & 0.146 & 0.293 & \underline{0.710} & 0.294 & 0.400 & 0.683 & 0.629 & 0.707 & 0.340 & 0.573 & 0.484 & \underline{0.681} \\
InteractVLM          & CVPR'25    & 0.225 & 0.416 & 0.799 & 0.368 & 0.119 & 0.246 & 0.660 & 0.261 & 0.279 & 0.685 & 0.635 & 0.488 & 0.293 & 0.570 & 0.403 & 0.610 \\
IAGNet$^{\ddagger}$  & ICCV'23    & \underline{0.278} & \underline{0.486} & \underline{0.837} & \underline{0.416} & 0.145 & \underline{0.294} & 0.705 & \underline{0.319} & 0.398 & 0.695 & \underline{0.731} & 0.692 & 0.313 & \underline{0.593} & 0.362 & 0.631 \\
GREAT                & CVPR'25    & 0.262 & 0.463 & 0.821 & 0.399 & 0.133 & 0.272 & 0.689 & 0.314 & 0.402 & 0.691 & 0.698 & 0.689 & 0.305 & 0.567 & 0.437 & 0.591 \\
HAMMER               & CVPR'26    & 0.224 & 0.415 & 0.793 & 0.362 & \underline{0.153} & 0.289 & 0.700 & 0.311 & 0.347 & 0.641 & 0.587 & 0.634 & \underline{0.348} & 0.565 & \underline{0.548} & 0.624 \\
\methodname{} (ours) & --         & \textbf{0.296} & \textbf{0.499} & \textbf{0.842} & \textbf{0.427} & \textbf{0.179} & \textbf{0.325} & \textbf{0.719} & \textbf{0.332} & \textbf{0.434} & \textbf{0.712} & \textbf{0.779} & \textbf{0.719} & \textbf{0.376} & \textbf{0.600} & \textbf{0.637} & \textbf{0.682} \\
\bottomrule
\end{tabular*}
\caption{Setting~1 localization and Setting~2 responsiveness with identical adapters and equal-weight group means. A constant predictor scores CIoU/Dir./Mag./Stab.\ $=0/0/0/1.000$; high Stab. with low CIoU can indicate under-response. Bold/underline mark highest/second-highest; $^{\dagger}$ denotes adapted fusion and $^{\ddagger}$ IAGNet with ground-truth boxes.}
\label{tab:main-results}
\end{table*}

\begin{table}[!t]
\centering
\small
\setlength{\tabcolsep}{1.5pt}
\begin{tabular*}{\columnwidth}{@{\extracolsep{\fill}} llcccc}
\toprule
Split & Method & aIoU$\uparrow$ & AP$\uparrow$ & AUC$\uparrow$ & SIM$\uparrow$ \\
\midrule
\multirow{4}{*}{Seen}
& IAGNet$^{\ddagger}$ & \underline{0.404} & 0.786 & 0.893 & 0.595 \\
& GREAT               & 0.400 & \underline{0.792} & \underline{0.902} & \underline{0.621} \\
& HAMMER              & 0.382 & 0.711 & 0.878 & 0.580 \\
& \methodname{}       & \textbf{0.474} & \textbf{0.813} & \textbf{0.911} & \textbf{0.663} \\
\midrule
\multirow{4}{*}{Unseen}
& IAGNet$^{\ddagger}$ & 0.078 & 0.326 & 0.695 & 0.186 \\
& GREAT               & 0.092 & 0.398 & 0.622 & 0.189 \\
& HAMMER              & \underline{0.093} & \underline{0.418} & \underline{0.739} & \underline{0.214} \\
& \methodname{}       & \textbf{0.133} & \textbf{0.430} & \textbf{0.802} & \textbf{0.273} \\
\bottomrule
\end{tabular*}
\caption{Contact-aligned PIADv2 subset. Bold/underline mark best and second-best; $^{\ddagger}$ denotes ground-truth boxes.}
\label{tab:piad-subset}
\end{table}

\paragraph{Protocols and selection.} Experiments use the seen and unseen \datasetname{} splits in Table~\ref{tab:splits}. Setting~1 trains on individual frames, reports aIoU, AP, ROC-AUC, and SIM, and selects checkpoints by a fixed four-metric maximin validation rule. Setting~2 freezes each model and trains an independent copy of the same response adapter with identical group-balanced unordered pairs, initialization, optimization, and budget. All choices use validation data only, and test evaluation begins after protocol lock. Confidence intervals use paired object-group bootstrap over the fixed evaluation pairs, so uncertainty is estimated from the same grouped evidence for every method. The auxiliary grounding corpus ($20{,}657$ records) contains no frame of any unseen test object or its source sequences, nor any frame of a seen test segment.

\paragraph{Comparisons.} We cover three families: intention-driven grounding (IAGNet \cite{yang2023grounding3dobjectaffordance}, GREAT \cite{shao2025greatgeometryintentioncollaborativeinference}, and HAMMER \cite{yao2026hammerharnessingmllmcrossmodal}); interaction perception (LEMON-3D \cite{yang2024lemon} and InteractVLM \cite{dwivedi2025interactvlm}); and image-to-point fusion (PMF \cite{zhuang2021pmf}, PFusion \cite{xu2018pointfusion}, and XMFNet \cite{aiello2022xmfnet}). Adapted fusion baselines receive the interaction image, object point cloud, supported text, and 3D heatmap supervision. IAGNet uses ground-truth hand and object boxes, marked by $\ddagger$.

\paragraph{Implementation.} Training uses RTX~4090 GPUs: seven for the contact grounder (about 3 hours), up to four per Setting~1 split (up to 5 hours), and one per Setting~2 adapter (under 20 minutes). Baselines follow their original Setting~1 schedules; all adapters use AdamW with batch size~32. Code (MIT), labels, the grounder, and checkpoints will be released on the project page, respecting the source-dataset licenses.

\begin{figure*}[!t]
\centering
\includegraphics[width=0.98\textwidth]{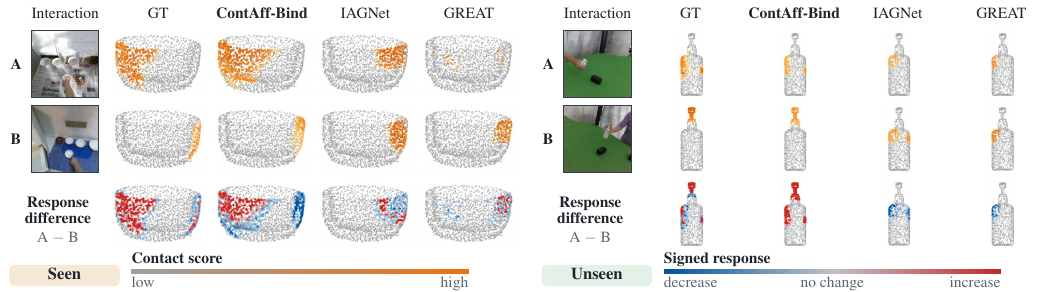}
\caption{Same-object response examples (seen left, unseen right). Each block shows endpoints A/B, ground-truth and predicted heatmaps, and signed pointwise differences. \methodname{} tracks contact changes more closely than IAGNet and GREAT.}
\label{fig:qualitative}
\end{figure*}

\subsection{Main Results}

\paragraph{Static localization.} Table~\ref{tab:main-results} reports contact-aligned localization. \methodname{} leads aIoU on both splits: $6.6\%$ over IAGNet$^{\ddagger}$ on seen objects ($0.296$ vs.\ $0.278$) and $17.0\%$ over HAMMER on unseen objects ($0.179$ vs.\ $0.153$). Object-group bootstrap ($B{=}10{,}000$) gives positive aIoU CIs against every baseline.

\paragraph{Interaction responsiveness.} Under equal pair capacity (Table~\ref{tab:main-results}), \methodname{} attains the highest point estimate on all four measures in both splits. Its joint CIoU/Stable Rate maxima show that stability is not merely explained by response suppression. On unseen objects, paired CIs for CIoU and Magnitude are positive against every baseline. XMFNet ranks last in seen Setting~1 aIoU ($0.219$) but second in seen CIoU ($0.408$), showing that endpoint-localization rank does not determine response-recovery rank.

\paragraph{Native versus recovered response.} Identity readout scores the frozen Setting~1 outputs without any pair training. On unseen objects, \methodname{} leads native CIoU, Direction, and Magnitude, as it does after adaptation. Elsewhere, rankings agree only partly: PFusion and PMF lead seen CIoU only natively, possibly via seen-instance cues, and HAMMER ranks sixth natively but second after adaptation in unseen CIoU, reflecting the head-scale effect that the adapter removes.

\paragraph{Qualitative interaction responses.} Figure~\ref{fig:qualitative} fixes object geometry and varies only the interaction image. Endpoint heatmaps show localization, while signed differences reveal repeated priors and displaced responses that remain hidden under Setting~1. Across both splits, \methodname{} follows the changed contact more closely than competing maps.

\paragraph{PIADv2 subset compatibility.} We evaluate the principal intention-driven methods on a contact-aligned PIADv2 subset under the same Setting~1 protocol and fixed validation criterion. Table~\ref{tab:piad-subset} reports both splits. \methodname{} leads all four metrics in both splits and improves aIoU over the strongest baseline by $17.1\%$ on seen objects and $43.0\%$ on unseen objects. Agreement across overlap, ranking, and distribution metrics shows that the advantage is not tied to one score. This confirms compatibility beyond the \datasetname{} distribution and its benchmark splits.

\subsection{Ablation Studies}

\begin{table}[!t]
\centering
\small
\setlength{\tabcolsep}{0.7pt}
\begin{tabular*}{\columnwidth}{@{\extracolsep{\fill}} c l ccccc}
\toprule
Split & Variant & S1 aIoU & S2 CIoU & Dir. & Mag. & Stab. \\
\midrule
\multirow{5}{*}{Seen}
 & Full       & 0.296 & 0.434 & 0.712 & 0.779 & 0.719 \\
 & w/o CE     & 0.221 & 0.333 & 0.697 & 0.525 & 0.622 \\
 & w/o Router & 0.223 & 0.365 & 0.705 & 0.662 & 0.654 \\
 & L1 only    & 0.260 & 0.350 & 0.664 & 0.727 & 0.605 \\
 & w/o CSB    & 0.219 & 0.330 & 0.601 & 0.551 & 0.606 \\
\midrule
\multirow{5}{*}{Unseen}
 & Full       & 0.179 & 0.376 & 0.600 & 0.637 & 0.682 \\
 & w/o CE     & 0.158 & 0.293 & 0.588 & 0.422 & 0.610 \\
 & w/o Router & 0.151 & 0.321 & 0.594 & 0.524 & 0.629 \\
 & L1 only    & 0.165 & 0.302 & 0.560 & 0.595 & 0.574 \\
 & w/o CSB    & 0.156 & 0.286 & 0.507 & 0.451 & 0.575 \\
\bottomrule
\end{tabular*}
\caption{Visual-preserving representation ablations. S1 reports localization aIoU; S2 uses independently trained copies of the identical response adapter for every frozen variant.}
\label{tab:ablations}
\end{table}

\begin{figure}[!ht]
\centering
\includegraphics[width=\columnwidth]{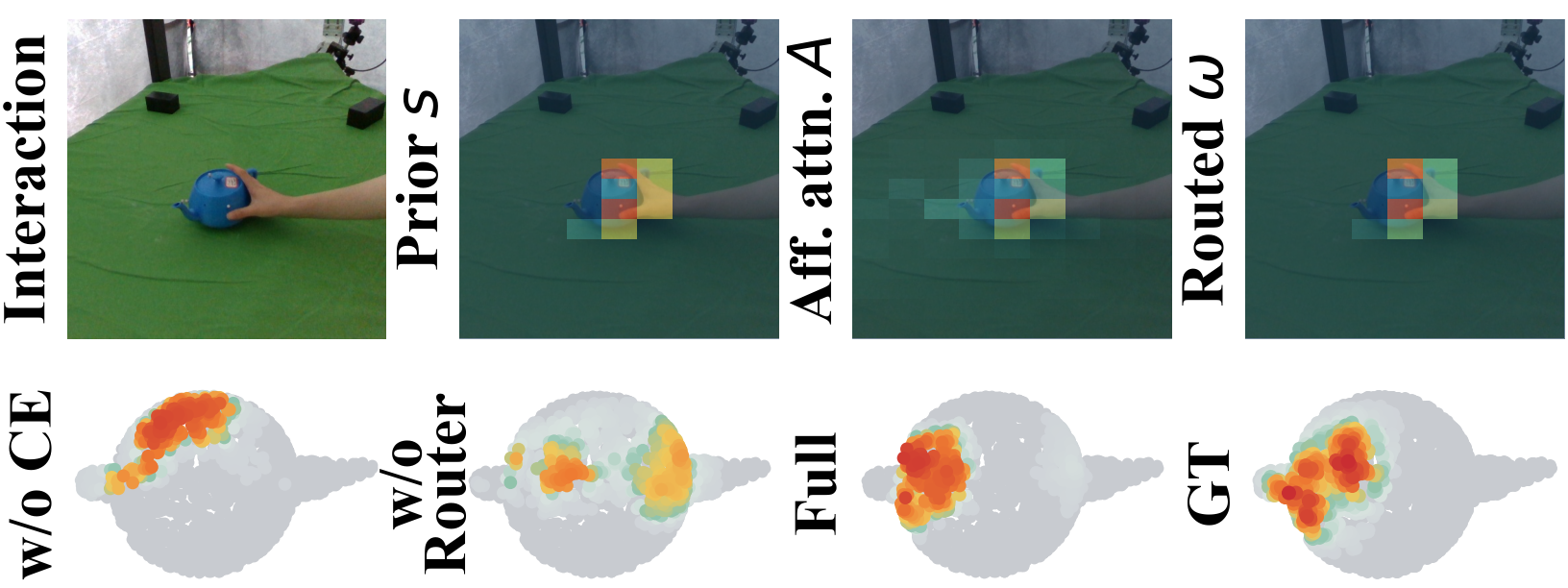}
\caption{Grounding and routing evidence. Prior and routed weights localize the depicted contact, while removing CE or Router weakens the resulting response.}
\label{fig:component-analysis}
\end{figure}

\begin{figure}[!t]
\centering
\includegraphics[width=\columnwidth]{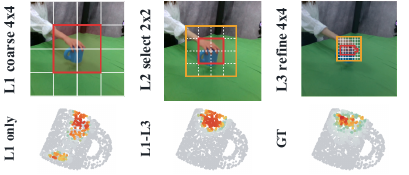}
\caption{Recursive grounding. Three levels remove the distant L1-only error and better match ground truth.}
\label{fig:recursive-analysis}
\end{figure}

\paragraph{Quantitative component effects.} Every visual-preserving ablation lowers Setting~1 aIoU and all four Setting~2 measures on both splits. Relative to Full, CIoU drops most without CSB, by $0.104/0.090$ on seen/unseen, versus $0.101/0.082$ without CE and $0.070/0.055$ without learned routing. Removing Router or CSB with the grounder unchanged also loses most of the gain. Since all variants retain generic visual conditioning, the losses isolate contact evidence, selective routing, and 3D binding.

\begin{figure}[!t]
\centering
\includegraphics[width=\columnwidth]{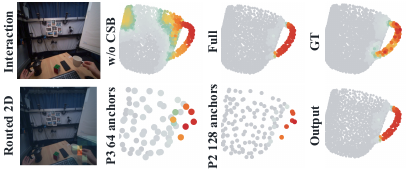}
\caption{CSB ablation. Removing CSB diffuses predictions; the full model better matches the contacted region.}
\label{fig:csb-analysis}
\end{figure}

\section{Conclusion}

Image-conditioned 3D affordance grounding should locate observed contact, not merely a plausible actionable region. We introduced \datasetname{}, whose frame-specific targets and same-object pairs separate localization from controlled response recovery, and \methodname{}, which preserves local evidence through recursive grounding, dense routing, and surface binding. It leads Setting~1 aIoU and all four controlled Setting~2 metrics on both \datasetname{} splits; the contact-aligned PIADv2 subset further confirms its localization advantage. Ranking changes across settings show that endpoint accuracy does not determine response recoverability. Together, our benchmark and model make faithfulness to the observed interaction measurable rather than assumed.

\section*{Acknowledgments}
This work was supported by funding from the National Key Research and Development Program of China (No.~2024YFB4709800), the Guangdong Outstanding Youth Fund (No.~2026B1515020015), and the Shenzhen Innovation in Science and Technology Foundation for The Excellent Youth Scholars (Grant No.~RCYX20231211090248064).

\bibliography{references}

\end{document}